\documentclass[a4paper,twocolumn,11pt,unpublished]{quantumarticle}
\pdfoutput=1
\usepackage{amsmath,amssymb,graphicx,booktabs,microtype}
\usepackage{hyperref}
\hypersetup{colorlinks=true,allcolors=quantumviolet,
 pdftitle={The shot cost of certifying variational gate updates},
 pdfauthor={Boxuan Ai, Yueyue Shi, Pengfei Gao, Hongbao Liu},
 pdfsubject={Fixed-confidence optimization of variational quantum circuits}}
\newcommand{\R}{\mathbb{R}}
\newcommand{\E}{\mathbb{E}}
\newcommand{\KL}{\mathrm{KL}}
\newcommand{\kl}{\mathrm{kl}}
\newcommand{\op}{\mathrm{op}}
\newcommand{\norm}[1]{\lVert #1\rVert}
\newcommand{\T}{^{\mathrm T}}
\newcommand{\dd}{\mathrm{d}}
\newcommand{\gap}{\Delta}
\newcommand{\stopc}{\mathrm{STOP}}
\newcommand{\move}{\mathrm{MOVE}}
\newcommand{\cost}{\mathcal W}
\newcommand{\ket}[1]{\lvert #1\rangle}
\newcommand{\bra}[1]{\langle #1\rvert}
\newcommand{\paperdoi}[1]{\href{https://doi.org/#1}{doi:\nolinkurl{#1}}}
\newcommand{\arxiv}[1]{\href{https://doi.org/10.48550/arXiv.#1}{arXiv:#1}}
\newcounter{result}
\newenvironment{claim}[2]{\par\medskip\refstepcounter{result}\noindent
  \textbf{#1 \theresult\ (#2).}\enspace\ignorespaces}{\par\medskip}
\newenvironment{proof}{\par\noindent\textbf{Proof.}\enspace\ignorespaces}
  {\unskip\nobreak\hfill\penalty50\hskip0.65em\hbox{\rule{1.15ex}{1.15ex}}\par\medskip}
\newcommand{\head}[1]{\par\medskip\noindent\textbf{#1.}\enspace}
\begin{document}
\title{Optimal shot complexity for certifying gate updates in variational quantum machine learning}
\author{Boxuan Ai}\thanks{Corresponding author.}
\author{Yueyue Shi}
\author{Pengfei Gao}
\author{Hongbao Liu}
\affiliation{China UnionPay, Shanghai, China}
\maketitle
\begin{abstract}
\begin{abstract}
Training a variational quantum machine-learning model repeatedly
reduces to deciding, from noisy measurement outcomes, whether an
individual parameterized gate should be updated. Every such decision
consumes shots, yet standard optimizers provide no finite-sample
guarantee that an accepted step actually lowers the loss or that
stopping is justified. For a linear readout with bounded per-shot
outcomes, we give an adaptive procedure that, with probability at
least $1-\delta$, either certifies that no gate improves the loss by
more than a target resolution $\tau$, or returns a replacement
improving it by at least $\tau/4$. For a gate whose local quadratic
model has spectral gap $\Delta_j$, the shot cost scales, up to a
logarithmic confidence factor, as the sum over gates of
$1/[\tau(\Delta_j+\tau)]$, and each measurement scale is learned
online without prior gap information. A matching minimax lower bound
holds even when all gates vary simultaneously and remains valid under
coherent joint queries. Accepted moves yield monotone fixed-tolerance
progress and, under weak gate interactions, a global suboptimality
bound. Simulations with up to $32$ gates and on a four-spin Ising model
reproduce the predicted $1/\tau^{2}$ scaling and identify regimes where
a fixed four-setting test is an inexpensive substitute for the full
certificate.
\end{abstract}

\end{abstract}

\section{Introduction}
Three expectation values determine the best angle of a single rotation. Ten determine a free single-qubit gate by quadratic interpolation. The number of settings says little about the measurements needed at each one. A noisy fit always has a minimizer, even if changing the gate can only raise the loss.

Consider $f(t)=c-A\cos(t-\phi)$ at $t=0$, with $A>0$. Near the minimum the available gain is $A(1-\cos\phi)\simeq A\phi^2/2$. The sine coefficient has magnitude $A|\sin\phi|$. For a gain of order $\tau\ll A$, the coefficient is of order $\sqrt{A\tau}$. A direct comparison of the two losses must resolve a difference of order $\tau$. Fitting the curve gives access to the larger signal. We ask whether this advantage survives when the amplitude is unknown and the procedure must choose among many gates.

\head{Main results}
At a fixed circuit, write $G_j$ for the largest loss reduction attainable by changing only gate $j$. For the gate families above, the loss is a Rayleigh quotient on a real unit sphere. The two lowest eigenvalues of its matrix have separation $\gap_j$, which can vanish. A shot at any setting returns one scalar in $[-1,1]$ with the specified mean. We seek either a certificate that $\max_j G_j\le\tau$ or one gate replacement that reduces the loss by at least $\tau/4$ and comes within $\tau/8$ of that gate's minimum.

Theorem~\ref{thm:main} bounds both the expected cost and the cost with high probability. It requires no prior spectral information and incurs no extra factor of $\log d$ or $\log\log(1/\tau)$. The matching converse concerns uniformly correct procedures with binary outcomes. It holds at every instance with $\max_j G_j<\tau/4$ and all query means in $[-1/2,1/2]$. In this regime the algorithm has to exclude improvements everywhere. Farther from a minimum, finding a single improving gate may be much cheaper.

The key geometric fact is that, at a resolved fitted gap $h$, a matrix error of size $r\le h$ costs at most $r^2/h$ in the loss of the fitted minimizer. This bound is sharp. A clipped, gap-dependent score then makes gates comparable even when some preliminary gap estimates are poor. For the converse, we couple the incumbent to orthogonal single-gate excitations. Any simultaneous change of gates has a limited total sensitivity to these perturbations.

Sections~\ref{sec:train}--\ref{sec:numerics} connect the decision to training. Simulations of the full procedure resolve its dependence on the local spectrum. A four-qubit calculation tests the direct certificate along a training trajectory. A separate experiment with direct noisy observations of gain isolates the cost of committing to a single decision threshold.

\subsection{Relation to previous work}
Sequential minimal optimization and Rotosolve exploit the sinusoidal dependence on one rotation angle \cite{nakanishi,ostaszewski}. Free quaternion selection extends this approach to a full single-qubit gate \cite{wada22,wada24}. Endo et al.\ analyze measurement designs and use perturbation theory to study the loss incurred by a noisy minimizer \cite{endo}. Their analysis already exhibits inverse spectral separations. The present question is how to turn the measured spectrum into a finite-sample guarantee that remains valid at a repeated eigenvalue.

For a single-frequency rotation, the exact gain is
\[
 G_j=\sqrt{(\partial_j F)^2+(\partial_{jj}F)^2}-\partial_{jj}F.
\]
This is precisely the coordinate-wise second-order residual of Pramanik and Chandra \cite[Def.~1]{qtml}. Their convergence analyses \cite{qtml,pramanik} ask how many iterations lead to small residuals. Our question concerns the measurements needed to certify the largest residual at a specified circuit, including gates with several degrees of freedom.

Gate landscape tomography reconstructs a local objective \cite{bendov}. Pedrielli et al.\ analyze bias in sequential minimal optimization \cite{pedrielli}. SubsCoRe allocates shots to control posterior uncertainty along a coordinate \cite{anders}, and Stalschus et al.\ adapt the measurement locations using prior information \cite{stalschus}. Gate freezing uses information from past iterations to concentrate work on poorly optimized gates \cite{freeze}. Here the event controlled at finite sample size is an incorrect decision about attainable improvement.

Shot allocation based on expected progress, stochastic line search and sampling of data and Hamiltonian terms have been studied in variational training \cite{icans,shoals,sweke,refoqus}. The measurement interface matters for lower bounds \cite{harrow}. In particular, allowing an arbitrary gate setting does not by itself provide a coherent oracle, analytic derivatives or a vector of outcomes from a single shot.

A quadratic response is also a stochastic eigenvector bandit \cite{huang}. Hessian-dependent bounds are known for stochastic optimization of shifted quadratics on a ball \cite{yu}. Our local form is homogeneous on a sphere. We keep the local dimension bounded and study the dependence on the number and spectra of the gates. The absence of a $\log d$ factor in approximate selection has a classical precedent in elimination algorithms \cite{evendar}. Grouping alternatives by statistical difficulty is also established \cite{zhou,lu}. Here a gate's score is a nonlinear spectral functional, its resolution cost is unknown, and queries may couple the alternatives. Our construction uses a modified score to separate the reliability of comparisons from the quality of the initial cost estimates. The converse uses the standard change-of-measure principle for adaptive experiments \cite{kaufmann,garivier}.

\section{The gate decision}
\label{sec:model}
For $j=1,\ldots,d$, take $2\le m_j\le4$ and let $x_j$ be a unit vector in $\R^{m_j}$, identified with its negative. The full setting is $x=(x_1,\ldots,x_d)$. Write $x^{j:q}$ for the setting obtained by replacing $x_j$ by $q$. Our model requires
\begin{equation}
 F(x^{j:q})=q\T M_j(x_{-j})q.
 \label{eq:model}
\end{equation}
Each $M_j$ is real symmetric with spectral norm $\norm{M_j}_\op\le1$. An additive constant can be included as a multiple of the identity. At a fixed $x$, let $e=x_j$ in block $j$ and define
\begin{equation}
 \begin{aligned}
 G_j&=e\T M_je-\lambda_1(M_j),\\
 \gap_j&=\lambda_2(M_j)-\lambda_1(M_j),\\
 w_j&=\frac{1}{\tau(\gap_j+\tau)},\qquad
 \cost_\tau(x)=\sum_jw_j .
 \end{aligned}
 \label{eq:weights}
\end{equation}
The gap is a property of the one-gate optimization problem. It need not equal a gap in the spectrum of a physical Hamiltonian.

\head{Circuit realization}
An unrestricted one-qubit gate up to global phase has the form
\begin{equation}
 U(q)=q_0 I-i(q_1X+q_2Y+q_3Z),\qquad \norm q_2=1 ,
 \label{eq:quat}
\end{equation}
where $X,Y,Z$ are Pauli matrices. If the gate occurs once, $U(q)\rho U(q)^\dagger$ is quadratic in real $q$. Fixed channels before and after it preserve the form of any linear readout. Taking the real symmetric part of the coefficient matrix gives \eqref{eq:model}. The norm bound follows from the range of the readout on all unit vectors. A fixed-axis rotation has $q=(\cos(t/2),\sin(t/2))$. In a basis where $t=0$ is the current angle, its local loss and matrix are
\begin{equation}
 \begin{aligned}
 f(t)&=c+a\cos t+b\sin t,\\
 M&=\begin{pmatrix}c+a&b\\b&c-a\end{pmatrix}.
 \end{aligned}
 \label{eq:angle}
\end{equation}
Thus $G=\sqrt{a^2+b^2}+a$ and $\gap=2\sqrt{a^2+b^2}$. A stationary maximum with $a>0$ and $b=0$ has $G=2a$.

\head{What a shot measures}
Conditional on any past history and the chosen setting $z$, a fresh shot $Y\in[-1,1]$ has mean $F(z)$. Fresh repetitions at a fixed setting are independent. For a Hamiltonian $H=\sum_\ell h_\ell P_\ell$ with Pauli terms, set $B=\sum_\ell |h_\ell|>0$, draw $\ell$ with probability $|h_\ell|/B$ and return the signed Pauli outcome. The mean is the energy divided by $B$. An absolute energy tolerance $\epsilon$ then corresponds to $\tau=\epsilon/B$, and the gaps in \eqref{eq:weights} are also divided by $B$.

For a quantum classifier draw a training example $(z,y)$ with $y\in\{-1,1\}$, measure a binary readout $Z_x(z)$ and return $-yZ_x(z)$. The empirical margin loss is $F(x)=-\E[yZ_x(z)]$, with the expectation over examples and measurements. The probability that the sampled prediction disagrees with its label is $(1+F(x))/2$. This is a guarantee for a randomized predictor on the training distribution. It gives no generalization bound or guarantee for thresholding a mean prediction. A squared loss on the mean, cross-entropy, or sharing the same variable across gates can invalidate \eqref{eq:model}.

\head{Decision rule}
For $0<\tau\le1/64$ and $0<\delta\le1/16$, a procedure must return one of two answers. With probability at least $1-\delta$ its answer must satisfy the corresponding condition
\begin{equation}
 \begin{aligned}
 \stopc&:\quad \max_j G_j\le\tau,\\
 \move(j,p)&:\quad F(x)-F(x^{j:p})\ge\tau/4,\\
              &\quad F(x^{j:p})-\lambda_1(M_j)\le\tau/8 .
 \end{aligned}
 \label{eq:contract}
\end{equation}

In the overlap either answer is allowed. The first inequality for a move prevents arbitrarily small accepted steps. The second asks that the update nearly solve its chosen local problem. A procedure is uniformly correct if this guarantee holds at every input in its specified class. All logarithms are natural unless a base is indicated.

\begin{claim}{Theorem}{Cost of a gate decision}\label{thm:main}
There is a uniformly correct procedure using only one-gate queries and no gap information. For a numerical constant $C$, put $B=C\cost_\tau(x)\log(1/\delta)$. Its shot count $N$ satisfies
\begin{equation}
 \begin{gathered}
 \E N\le B,\\
 \Pr\{\text{valid answer and } N\le B\}\ge1-\delta .
 \end{gathered}
 \label{eq:main}
\end{equation}
Conversely, suppose the outcome is binary in $\{-1,1\}$ and the procedure is uniformly correct over bounded means satisfying \eqref{eq:model}. At every such instance with $\sup_z|F(z)|\le1/2$ and $\max_jG_j<\tau/4$, even an adaptive procedure varying all gates per shot satisfies
\begin{equation}
  \E N\ge c\cost_\tau(x)\log(1/\delta).
  \label{eq:lb}
\end{equation}
The lower bound also holds within a physical family of binary measurements on products of gate states specified in Section~\ref{sec:lower}. One may take $c=1/48$.
\end{claim}

The upper bound is proved in Sections~\ref{sec:geometry} and \ref{sec:selection}. Section~\ref{sec:lower} proves the converse. If all $\gap_j$ exceed a fixed $\gamma>0$, the upper bound is at most $Cd\log(1/\delta)/(\gamma\tau)$. A gate with $\gap_j\le\tau$ contributes between $1/(2\tau^2)$ and $1/\tau^2$ to $\cost_\tau$. This interpolation concerns the required precision of the measurements. The constants in the proof are conservative.

\section{What the fitted gate matrix certifies}
\label{sec:geometry}
Fix a gate and suppress its index. Let $A$ be a symmetric estimate of $M$ with $\norm{A-M}_\op\le r$, and let $p$ be any unit bottom eigenvector of $A$. Write
\[
 \begin{aligned}
 h&=\lambda_2(A)-\lambda_1(A),\\
 H&=e\T Ae-\lambda_1(A),\\
 D&=e\T Me-p\T Mp .
 \end{aligned}
\]
Thus $H$ is the fitted improvement, $D$ the improvement realized in the mean loss and $G-D$ the excess loss of $p$. For unit vectors put $P_v=vv^\mathrm{T}$ and define
\[
 \dd(u,v)=\sqrt{1-(u\T v)^2}=\norm{P_u-P_v}_\op .
\]
This distance ignores the sign of a gate. The two possibly nonzero eigenvalues of $P_u-P_v$ are $\pm\dd(u,v)$, as follows by restriction to their span.

\begin{claim}{Proposition}{Exact deterministic minimax regret}\label{prop:ball}
For a symmetric matrix $A$ of order at least two define
\[
 \mathcal R(z)=\sup_{\substack{B=B\T\\\norm{B-A}_\op\le r}}
                \{z\T Bz-\lambda_1(B)\},\qquad \norm z_2=1 .
\]
Then
\begin{equation}
 \begin{aligned}
 \min_z \mathcal R(z)&=\mathcal R(p)=R(h,r),\\
 R(h,r)&=\begin{cases}
    r^2/h & 0\le r\le h,\ h>0,\\
    2r-h & \text{otherwise}.\end{cases}\end{aligned}
 \label{eq:regret}
\end{equation}
Moreover, for the incumbent and its proposed replacement,
\begin{equation}
 \begin{gathered}
 |D-H|\le 2r\,\dd(e,p),\qquad H\ge h\,\dd(e,p)^2,\\
 0\le G-D\le R(h,r).
 \end{gathered}
 \label{eq:gain}
\end{equation}
\end{claim}

\begin{proof}
For each unit $z$, optimizing first over the perturbation gives
\begin{equation}
 \mathcal R(z)=\max_{\norm v_2=1}
       \{z\T Az-v\T Av+2r\,\dd(z,v)\}.
 \label{eq:dual}
\end{equation}
Indeed the linear functional of $B-A$ has coefficient $P_z-P_v$. Its maximum is $r$ times the sum of the absolute eigenvalues of this difference, attained by taking the perturbation to have the corresponding eigenvalue signs times $r$. Both optimizations are maxima over compact sets.

For $z=p$, fixing $s=\dd(p,v)$ makes the smallest possible $v\T Av$ equal to $\lambda_1(A)+hs^2$. Choose the perpendicular component of $v$ along a second eigenvector. Thus $\mathcal R(p)=\max_{0\le s\le1}(2rs-hs^2)$, giving \eqref{eq:regret}.

For an arbitrary $z$, choose a unit $y$ orthogonal to $z$ within the span of two bottom eigenvectors. Such a vector exists by dimension. Take $v=\sqrt{1-s^2}\,z\pm sy$, with the sign chosen so the cross term in $v\T Av$ is nonpositive. Then $\dd(z,v)=s$ and
\[
 z\T Az-v\T Av\ \ge\ s^2(z\T Az-y\T Ay)\ \ge\ -hs^2 .
\]
Substitution in \eqref{eq:dual} proves the reverse minimax inequality. Applying the same projector calculation to $e,p$ gives the first bound in \eqref{eq:gain}. The other two follow from the regret formula and the spectral decomposition of $A$.
\end{proof}

The equality is for the full symmetric norm ball and deterministic choices of the final gate. Intersecting the ball with the set of contractions keeps the upper bounds valid. If $\norm A_\op+r\le1$, the intersection changes nothing. A randomized choice judged only by average regret is a different decision problem.

\head{A direct certificate}
When a valid radius is already available, the inequalities
\begin{align}
 H+2r\,\dd(e,p)+R(h,r)&\le\tau , \label{eq:directstop}\\
 H-2r\,\dd(e,p)&\ge\tau/4,\quad R(h,r)\le\tau/8 \label{eq:directmove}
\end{align}
respectively certify that the block can be left unchanged or that $p$ can be accepted. The first test must hold for every gate to certify a stop over all gates. Reusing a fixed-sample radius across arbitrary stopping times would be unjustified. The construction below specifies its batches and failure probabilities.

\begin{figure}[tb]
\centering
\includegraphics[width=\columnwidth]{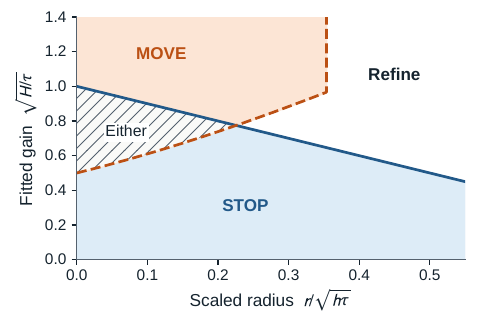}
\caption{Direct certificates for an angle at $h=4\tau$. Write $t=r/\sqrt{h\tau}$ and $y=\sqrt{H/\tau}$. Below the solid boundary $y=1-t$, the gate passes the stop test. A move is certified for $y\ge t+\sqrt{t^2+1/4}$ and $t\le1/\sqrt8$ (dashed boundary). Both tests pass in the hatched region. The white region calls for a tighter fit.}
\label{fig:certificate}
\end{figure}

For an angle, $H=h\,\dd(e,p)^2$ whenever $h>0$. Figure~\ref{fig:certificate} shows why it helps to leave overlap between the two decisions. As the radius decreases, a certificate becomes available even at the minimum gain required of a move.

\head{A two-level calculation}
For $M=\operatorname{diag}(0,\gap)$ with $\gap>0$ and $e=(\cos\theta,\sin\theta)$, the gain is $\gap\sin^2\theta$. If the fitted matrix has an off-diagonal error $b$, its bottom eigenvector has true excess loss
\[
 \frac{\gap}{2}\left(1-\frac{\gap}{\sqrt{\gap^2+4b^2}}\right).
\]
For $|b|\ll\gap$ this is $b^2/\gap+O(b^4/\gap^3)$. Equation~\eqref{eq:regret} gives a worst-case statement in terms of the observed gap and remains defined as that gap vanishes.

\subsection{A score that can be compared at a prescribed cost}
Define $c_\tau(g)=\min\{1,g/\tau\}$ for $g\ge0$. At a scale $s\ge\tau$, assign the score
\begin{equation}
 \begin{aligned}
 a_s(v)&=\min\{1,2\sqrt{(v+\tau)/s}\},\\
 S_s(M,e)&=a_s(\gap)c_\tau(G).
 \end{aligned}
 \label{eq:score}
\end{equation}
The scale will be selected from preliminary measurements. It may be too large, in which case the assigned number of shots will be too small to estimate the original clipped gain. The factor $a_s$ reduces that gate's score. If $s\le4(\gap+\tau)$ the score is unchanged. For every $s$ a large score implies a large true gain.

\begin{claim}{Lemma}{Stability at an arbitrary assigned scale}\label{lem:score}
For all symmetric $M,A$ and all $s\ge\tau$,
\begin{equation}
 |S_s(M,e)-S_s(A,e)|\le \frac{8\norm{M-A}_\op}{\sqrt{\tau s}} .
 \label{eq:lip}
\end{equation}
No event concerning the quality of $s$ is required.
\end{claim}
\begin{proof}
Let $r=\norm{M-A}_\op$. We first prove
\begin{equation}
 |c_\tau(G)-c_\tau(H)|\le \frac{2\sqrt 2\,r}{\sqrt{\tau(h+\tau)}} .
 \label{eq:clip}
\end{equation}
If $h\le\tau$, use $|G-H|\le2r$, since each of the Rayleigh value and the minimum changes by at most $r$. For $h>\tau$, \eqref{eq:gain} and $R(h,r)\le r^2/h$ imply
\[
 H-2r\sqrt{H/h}\ \le\ G\ \le\ (\sqrt H+r/\sqrt h)^2 .
\]
The upper inequality bounds $c_\tau(G)-c_\tau(H)$ by $2r/\sqrt{h\tau}$ because $t\mapsto\min(1,t^2)$ is $2$-Lipschitz on the nonnegative half-line. For the reverse difference, if $H\le\tau$, use the lower inequality directly. If $H>\tau$, the claim is trivial when $2r\ge\sqrt{h\tau}$. Otherwise $G\ge H(1-2r/\sqrt{h\tau})\ge\tau(1-2r/\sqrt{h\tau})$. This gives \eqref{eq:clip} in every case.

The variational characterization of eigenvalues gives $|\gap-h|\le2r$. The derivative of the untruncated square-root factor on $[0,\infty)$ is at most $1/\sqrt{\tau s}$. Consequently
\[
 |a_s(\gap)-a_s(h)|\le\frac{2r}{\sqrt{\tau s}},\quad
 a_s(h)\le 2\sqrt{(h+\tau)/s}.
\]
Use the first inequality on the factor difference and the second to multiply \eqref{eq:clip}. The resulting constant is $2+4\sqrt2<8$.
\end{proof}

\section{Gate selection with unknown gaps}
\label{sec:selection}
We give all sampling rules explicitly. Each call below uses fresh shots. Ties in an eigenspace or a comparison can be resolved by any fixed measurable rule. For example, project the first coordinate vector with nonzero projection onto the eigenspace and normalize it.

\subsection{Fitting a block and choosing its scale}
In dimension $m$, write $K=m(m+1)/2$. Query the standard basis vectors $v_a$ and the vectors $(v_a+v_b)/\sqrt2$ for $a<b$. If the corresponding means are estimated by $Y_a,Y_{ab}$, set
\[
 A_{aa}=Y_a,\qquad A_{ab}=A_{ba}=Y_{ab}-(Y_a+Y_b)/2 .
\]
For a target radius $r>0$ and failure probability $\beta$, let $\mathrm{Fit}(r,\beta)$ use
\begin{equation}
 n_m(r,\beta)=\left\lceil 8m^2 r^{-2}\log(2K/\beta)\right\rceil
 \label{eq:fit}
\end{equation}
shots at each of the $K$ settings. Hoeffding's inequality \cite{hoeffding} makes every mean accurate to $r/(2m)$ simultaneously with probability at least $1-\beta$. Every entry then has error at most $r/m$, so the maximum absolute row sum gives $\norm{M-A}_\op\le r$. The construction uses three settings for an angle and ten for an unrestricted gate. It is chosen for transparent constants, without an optimality claim about the design.

For each gate try $s=2,1,1/2,\ldots$ down to the last scale $s_{\min}$ in $[\tau,2\tau)$. At each scale run
\begin{equation}
   \mathrm{Fit}\bigl(s/8,(\delta/16)^{s/\tau}\bigr).
   \label{eq:pilot}
\end{equation}
For numerical evaluation use $\log(2K)+(s/\tau)L$ in \eqref{eq:fit}, where $L=\log(16/\delta)$, to avoid underflow. Stop at the first empirical gap $h\ge s$ or at $s_{\min}$, whichever comes first. Record $s_j=s$ and $u_j=1/(\tau s_j)$. Only the scale is used in subsequent comparisons.

\begin{claim}{Lemma}{Preliminary cost and preservation of one gate}\label{lem:pilot}
For each fixed $j$,
\begin{equation}
 \begin{aligned}
 \Pr\{s_j>4(\gap_j+\tau)\}&\le\delta/8,\\
 \E[(u_j-5w_j)_+]&\le(\delta/16)w_j ,
 \end{aligned}
 \label{eq:pilotbound}
\end{equation}
where $b_+=\max(0,b)$. The preliminary shots used for gate $j$ are bounded deterministically by $CLu_j$.
\end{claim}
\begin{proof}
At any reached scale the error in the estimated gap is at most $s/4$ except with the conditional failure probability in \eqref{eq:pilot}. Summing over the possible scales costs at most $\sum_{k\ge0}(\delta/16)^{2^k}\le\delta/8$. On this event of simultaneous accuracy for one gate, stopping above the floor implies $\gap_j\ge3s_j/4$. The floor itself is below $2\tau$.

If $\gap_j<4\tau$, then $u_j\le1/\tau^2\le5w_j$. Otherwise choose a scale $s_0$ in $[\gap_j/4,\gap_j/2]$ on the grid. If the algorithm stops by this scale, $u_j/w_j\le4(\gap_j+\tau)/\gap_j\le5$. Passing this scale requires a failed fit there, since an accurate fit has $h\ge\gap_j-s_0/4>s_0$. For $t=\gap_j/\tau\ge4$, this probability is at most $(\delta/16)^{t/4}$. Since $u_j/w_j\le1+t$, we have
\[
 \E[(u_j/w_j-5)_+]\le (t-4)(\delta/16)^{t/4}\le\delta/16 .
\]
The last step uses $v\exp(-vL/4)\le4/(\exp(1)L)<1$ for $v\ge0$. Finally, \eqref{eq:fit} gives a cost at most $CL/(\tau s)$ at scale $s$. This geometric sum is bounded by twice its last such bound.
\end{proof}

In particular, linearity of expectation and Markov's inequality applied to the sum of the positive excesses give
\begin{equation}
 \begin{gathered}
 \E\sum_j u_j\le 6\cost_\tau(x),\\
 \Pr\bigg\{\sum_j u_j>6\cost_\tau(x)\bigg\}\le\delta/16 .
 \end{gathered}
 \label{eq:costpilot}
\end{equation}
A union bound over all preliminary estimates would lose the feature of \eqref{eq:costpilot} that matters here.

\subsection{Comparisons within and across scales}
Conditional on the preliminary data, the quantities $S_j=S_{s_j}(M_j,x_j)$ are fixed. To estimate $S_j$ within $\eta$ with failure probability $\beta$, define $\mathrm{Score}(j,\eta,\beta)$ by
\begin{equation}
 \begin{aligned}
 A&\gets\mathrm{Fit}\bigl(\eta\sqrt{\tau s_j}/8,\beta\bigr),\\
 \widehat S_j&\gets S_{s_j}(A,x_j).
 \end{aligned}
 \label{eq:scorecall}
\end{equation}
Return the fitted matrix as well. For $0<\eta,\beta\le1/2$, Lemma~\ref{lem:score} gives the stated accuracy at cost at most $Cu_j\eta^{-2}\log(1/\beta)$. This holds conditional on any history preceding the fresh call.

\begin{center}
\begin{minipage}{0.96\linewidth}
\hrule\medskip
\textbf{Algorithm 1. A certified gate decision at $x$}\par\smallskip
\noindent\textbf{1.} Assign $s_j,u_j$ by \eqref{eq:pilot}. Put gates of equal $u_j$ into one group. Let $u_*$ be the largest occupied cost.\par
\noindent\textbf{2.} In each group, start at round $k=1$. Pair the remaining gates in index order. For each member of a pair call \eqref{eq:scorecall} with
\[
  \eta_k=\frac{1}{16k(k+1)},\qquad
  \beta_k=\frac{\delta}{8k(k+1)} .
\]
Keep the higher estimate in each pair and advance an unpaired gate. Increment $k$ and repeat until one representative remains.\par
\noindent\textbf{3.} For each representative of cost $u$, call \eqref{eq:scorecall} afresh with $\eta=1/16$ and $\beta=\delta u/(8u_*)$. Retain the representative $j$ with the highest final estimate and its matrix $A$.\par
\noindent\textbf{4.} Return $\stopc$ if this estimate is below $1/2$. Otherwise return $\move(j,p)$ with $p$ a bottom eigenvector of $A$.\par\medskip
\hrule
\end{minipage}
\end{center}

\subsection{Proof of the upper bound in Theorem~\ref{thm:main}}
\head{A valid stop}
Fix an index $j_0$ attaining $\max_jG_j$ before any sampling, with ties broken by index. Suppose $G_{j_0}\ge\tau$. Except with probability $\delta/8$, Lemma~\ref{lem:pilot} ensures $S_{j_0}=1$. Follow this gate through its group. If it loses, follow the winner of that match, continuing with the winner at every subsequent match along this path. Conditional on all previous outcomes, there are at most two relevant score calls in round $k$. Except with probability at most $2\sum_k\beta_k=\delta/4$, the score of the tracked gate falls by at most $2\eta_k$ per round. Its group's representative then has score at least $1-2\sum_k\eta_k=7/8$. This reasoning does not require any accuracy guarantee on a match off the tracked path.

The occupied costs are dyadic, so $\sum_{\text{groups}}u/u_*\le2$. With conditional probability at least $1-\delta/4$ all final fits obey their specified norm bounds. The representative just tracked has final estimate at least $13/16$. Thus a stop cannot occur on these events when any $G_j\ge\tau$. When all $G_j<\tau$ a stop is already valid.

\head{A valid move}
On the same final-fit event, any selected gate with estimated score at least $1/2$ has
\[
 \begin{gathered}
 H\ge\tau/2,\qquad h+\tau\ge s_j/16,\\
 r=\sqrt{\tau s_j}/128\le\sqrt{\tau(h+\tau)}/32 .
 \end{gathered}
\]
For $h\le\tau$, \eqref{eq:gain} gives $D\ge H-2r>\tau/4$ and $G-D\le2r<\tau/8$. For $h>\tau$,
\[
 D\ge H\left(1-\frac{2r}{\sqrt{Hh}}\right)\ge\frac78 H.
\]
Also $G-D\le r^2/h\le\tau/512$ in this case. Both conclusions use the very fit that selected the gate. The event covers every representative, so the selection does not invalidate the certificate.

\head{Accounting for all measurements}
A group of size $n$ and cost $u$ has at most $2n/2^{k-1}$ participants in any played round $k$. Counting every match, the total cost within that group is bounded by
\[
 Cnu\sum_{k\ge1}2^{1-k} k^2(k+1)^2\{L+\log(k+1)\}
 \le C'nuL .
\]
Final comparisons cost at most $C\sum_{\rm groups} u\{L+\log(u_*/u)\}\le C'u_*L$ by summing over $u=u_*2^{-k}$ for $k\ge0$. The total including the preliminary stage is at most $CL\sum_j u_j$. Equation~\eqref{eq:costpilot} gives both cost guarantees. The failure allowances for preserving the initial gate, its path, the final fits and the total cost sum to at most $(1/8+1/4+1/4+1/16)\delta<\delta$. This proves \eqref{eq:main}.

\head{Settings and latency}
One fixed circuit requires at most $\sum_j m_j(m_j+1)/2\le10d$ distinct choices of trainable gates across all calls. Auxiliary random choices of examples or measured terms are separate. If independent fits can be batched, the number of adaptive rounds is at most the number of pilot scales plus $\lceil\log_2 d\rceil+1$. The absence of a logarithmic factor in shot count does not remove this latency. Late tournament rounds can dominate the cost at moderate $d$ (Fig.~\ref{fig:spectra}).

\head{Choosing the cheaper comparison}
There is a simple way to retain the bound when the number of gates is modest. After the pilot, consider a simultaneous scan that calls \eqref{eq:scorecall} once per gate with $\eta=1/16$ and $\beta=\delta/(8d)$. Apply step~4 to the largest score. All scan fits are accurate with conditional probability at least $1-\delta/8$. On this event the preserved gate scores at least $15/16$ whenever its gain is at least $\tau$. The move proof applies unchanged.

For equal block dimensions the pilot fixes the costs of both branches, since the size of each round is independent of the winners. Choose the cheaper branch before drawing any comparison samples. For different dimensions, bound the tournament cost using the largest dimension in each group and choose the scan if its cost is below this bound. The same geometric sums apply since $m_j\le4$. Conditioning on the pilot justifies the choice without an additional error allocation. The resulting procedure retains Theorem~\ref{thm:main}.

\section{Lower bounds with simultaneous gate queries}
\label{sec:lower}
We now assume that a query of mean $a$ returns $+1$ with probability $(1+a)/2$ and $-1$ otherwise. The queried mean is hidden. This section allows arbitrary adaptive joint settings and internal randomness. It does not grant access to a circuit description encoding the unknown coefficients.

\subsection{Information in a stopped experiment}
Let $P_a$ denote the binary law just defined. Using $\log t\le t-1$ in relative entropy gives
\begin{equation}
 \KL(P_a\Vert P_b)\le\frac{(a-b)^2}{1-b^2}\le 3(a-b)^2
 \quad (|b|\le3/4).
 \label{eq:binary}
\end{equation}
For mean functions $F,F'$ and any event $E$ determined by the answer at stopping time $N$,
\begin{equation}
 \kl(\Pr_F(E),\Pr_{F'}(E))
 \le \E_F\sum_{t=1}^{N}
    \KL(P_{F(Z_t)}\Vert P_{F'(Z_t)}) ,
 \label{eq:adaptive}
\end{equation}
where $\kl$ denotes relative entropy between Bernoulli probabilities and $Z_t$ is the queried setting. To see this, include the internal seed in the transcript and pad it after stopping with a common symbol. The chain rule up to a deterministic horizon $n$ leaves only the terms for shots taken. Data processing applied to $E\cap\{N\le n\}$ and passage to the limit give \eqref{eq:adaptive}. Procedures are assumed to terminate almost surely. Infinite expected cost already implies the claimed lower bounds.

When an event has probability at most $1/2$ under the base law and at least $1-\delta$ under the other law, its binary relative entropy is at least $\tfrac12\log(1/\delta)-\log 2\ge\tfrac14\log(1/\delta)$. This follows by expanding $\kl$ and bounding binary entropy by $\log 2$.

\subsection{One alternative for each gate}
Fix a base mean $F$ as in the converse of Theorem~\ref{thm:main}, and write $e_j=x_j$. In the span of two bottom eigenvectors of $M_j$, choose a unit vector $y_j$ perpendicular to $e_j$. Then
\[
 y_j\T M_jy_j-e_j\T M_je_j\le\gap_j .
\]
For a joint query $z=(z_1,\ldots,z_d)$ define
\[
 a_0(z)=\prod_k e_k\T z_k,\qquad
 a_j(z)=(y_j\T z_j)\prod_{k\ne j}e_k\T z_k .
\]
These are amplitudes of a unit product vector along $d+1$ orthonormal directions. In particular,
\begin{equation}
 4 a_0(z)^2\sum_j a_j(z)^2\le1 .
 \label{eq:orth}
\end{equation}
Take $\alpha_j=\sqrt{2\tau(\gap_j+2\tau)}$ and form the alternatives
\begin{equation}
 F^{(j)}(z)=F(z)+2\sigma_j\alpha_j a_0(z)a_j(z),\quad \sigma_j=\pm1 .
 \label{eq:alts}
\end{equation}
Each added term is quadratic separately in every gate. Since $\sup|F|\le1/2$, every local spectrum lies in $[-1/2,1/2]$, so $\gap_j\le1$ and $\alpha_j\le1/4$. Hence $|F^{(j)}|\le3/4$. The sign is chosen to reinforce the off-diagonal entry $e_j\T M_j y_j$. At the incumbent the value is unchanged. In the plane spanned by $e_j,y_j$, subtracting the incumbent value gives a matrix with upper left entry zero, lower right entry at most $\gap_j$ and off-diagonal magnitude at least $\alpha_j$. Its smallest eigenvalue is at most
\[
 \frac{\gap_j-\sqrt{\gap_j^2+4\alpha_j^2}}{2}=-2\tau .
\]
Thus $F^{(j)}$ rules out a stop. The base rules out every move. In particular the event of returning a move has probability at most $\delta$ at the base and at least $1-\delta$ under each alternative.

Applying \eqref{eq:adaptive} to each alternative, dividing by $\alpha_j^2$ and summing yields
\begin{align}
 &\frac{\log(1/\delta)}4\sum_j\frac{1}{\alpha_j^2}\nonumber\\
 &\quad\le 3\,\E_F\sum_{t=1}^N\sum_j
 \frac{|F(Z_t)-F^{(j)}(Z_t)|^2}{\alpha_j^2}\nonumber\\
 &\quad\le 3\,\E_F N . \label{eq:directsum}
\end{align}
The last inequality holds separately for every possible query by \eqref{eq:orth}. As $\alpha_j^2\le4\tau(\gap_j+\tau)$, \eqref{eq:lb} follows with $c=1/48$. The proof uses only the minimum improvement required of a move. It still applies if the near-optimality requirement on that move is dropped.

\subsection{A quantum realization with arbitrary gap profiles}
For a free gate let $\ket{\Phi}=(\ket{00}+\ket{11})/\sqrt2$. Applying $I,-iX,-iY,-iZ$ to its first half gives an orthonormal basis, by the Hilbert--Schmidt orthogonality of the four matrices. Equation~\eqref{eq:quat} therefore prepares a state whose components in this basis are exactly $q$. A two-dimensional great circle of this construction suffices for a fixed-axis rotation. One may also use a three-dimensional subspace for a variable axis at fixed angle $\pi$.

Use a separate pair per gate. In the resulting tensor product let $\ket{0}$ denote the incumbent product vector and $\ket{j}$ the product with $e_j$ replaced by $y_j$. For any real symmetric contraction $B$, a binary measurement with effects $(I\pm B)/2$ has mean $\bra z B\ket z$ on a joint product state. The perturbation in \eqref{eq:alts} is realized by adding
\[
 \sigma_j\alpha_j\bigl(\ket0\bra j+\ket j\bra0\bigr)
\]
to $B$. Uniform correctness is required for all such contractions. At any base with $\norm B_\op\le1/2$ and $\max_jG_j<\tau/4$ the alternatives are valid contractions and force a different decision. The argument also works for arbitrary single-copy probe states chosen from the previous classical record, provided that the only observation is the binary outcome. No entangled reference or post-measurement state is retained. Indeed for a density matrix $\rho$, positivity implies $\sum_j4|\bra0\rho\ket j|^2\le4\rho_{00}\sum_j\rho_{jj}\le1$. Here the local decision is still defined on product gates.

To prescribe any $\gap_j\in[0,1/2]$, let $\Pi_j$ project onto the subspace with gate $j$ perpendicular to $e_j$ and all other factors fixed at their incumbents. Set
\begin{equation}
 B_0=\sum_j\gap_j\Pi_j .
 \label{eq:base}
\end{equation}
These subspaces are orthogonal. Thus $\norm{B_0}_\op=\max_j\gap_j$, all local gains are zero, and each local matrix is $\gap_j(I-P_{e_j})$. This proves physical realizability without requiring the sum of the gaps to be small. The hidden measurement may be nonlocal. The conclusion is an oracle bound, with no implication that a known Pauli decomposition or a richer measurement record cannot be exploited.

\subsection{A single gate away from the stopping region}
For one gate the output in \eqref{eq:contract}, interpreted as $z=e$ on a stop and $z=p$ on a move, always has excess loss at most $\tau$ on success. This observation yields a complementary pointwise converse.

\begin{claim}{Proposition}{One-gate estimation lower bound}\label{prop:one}
Consider binary queries $q\T Mq$ and a procedure returning a unit $z$ with $z\T Mz-\lambda_1(M)\le\tau$ with probability at least $1-\delta$ for every symmetric contraction. At every $M$ with $\norm M_\op\le1/2$,
\[
 \E_M N\ \ge\ \frac{c\log(1/\delta)}{\tau(\gap+\tau)} .
\]
\end{claim}
\begin{proof}
Let $v_1,v_2$ be orthonormal eigenvectors for the two lowest eigenvalues of $M$. Take $\alpha=\sqrt{2\tau(\gap+2\tau)}$ and set
\[
 M_\pm=M\pm\alpha(v_1v_2\T+v_2v_1\T).
\]
Both matrices have norm at most $3/4$. The same two-dimensional calculation as above gives $\lambda_1(M_\pm)=\lambda_1(M)-2\tau$. The two sets of acceptable outputs are disjoint. If $z$ were acceptable for both, averaging its Rayleigh values would give $z\T Mz\le\lambda_1(M)-\tau$. At least one of the two sets therefore has probability at most $1/2$ under the base law. It has probability at least $1-\delta$ under its corresponding alternative. Each query changes the mean by at most $\alpha$, so \eqref{eq:binary} and \eqref{eq:adaptive} give the claim with $c=1/48$.
\end{proof}

\section{Training with certified updates}
\label{sec:train}
At a fixed tolerance, start at any $x^0$. Apply Algorithm~1, accept the returned replacement on a move and recompute at the new circuit. End on a stop. No data from an earlier setting are treated as observations of a later local matrix.

\begin{claim}{Corollary}{Monotone training at fixed tolerance}\label{cor:training}
Set $B_\tau=1+\lfloor8/\tau\rfloor$ and use failure probability $\delta/B_\tau$ per decision. Cap the procedure at $B_\tau$ calls, reporting no certificate if the cap is exhausted without a stop. With probability at least $1-\delta$, every replacement decreases $F$ by at least $\tau/4$, a stop occurs at some $x^T$ with $\max_jG_j(x^T)\le\tau$, and the total shot count satisfies
\begin{equation}
 \begin{aligned}
 N_{\rm total}&\le C\log(B_\tau/\delta)\sum_{t=0}^T\cost_\tau(x^t)\\
 &\le\frac{CdB_\tau}{\tau^2}\log(B_\tau/\delta).
 \end{aligned}
 \label{eq:train}
\end{equation}
\end{claim}
\begin{proof}
Conditional on the circuit before a call, Theorem~\ref{thm:main} bounds the probability of an incorrect answer or excessive cost. A union bound over calls controls both. Since the range of $F$ has length at most two, at most $\lfloor8/\tau\rfloor$ moves can occur on this event. Summing \eqref{eq:main} and using $\gap_j\ge0$ gives \eqref{eq:train}.
\end{proof}

A stop also controls derivatives. On the sphere the tangent gradient in block $j$ is $2(I-P_{x_j})M_jx_j$. Its squared norm is four times the spectral variance in state $x_j$. With $A=M_j-\lambda_1(M_j)I$ one has $0\le A\le2I$ and $A^2\le2A$ in the positive semidefinite order. Thus the squared norm is at most $8G_j$. For an angle, \eqref{eq:angle} gives the more precise relations
\begin{equation}
 f'(0)^2=G_j(\gap_j-G_j),\qquad f''(0)=\gap_j/2-G_j .
 \label{eq:derivatives}
\end{equation}
In particular a stop tests more than a first derivative. It gives no joint second-order condition across different gates.

\head{A strict one-gate minimum can be suboptimal}
For two real two-component gates let $t_j$ be the square of the second component and set $F=(t_1+t_2)/4-t_1t_2$. At $t_1=t_2=0$ both gains vanish and both gaps are $1/4$. Every nontrivial change of just one projective gate raises the loss. At $t_1=t_2=1$ the loss is $-1/2$. This is a bounded separately quadratic loss, realized by a diagonal measurement in the product basis of Section~\ref{sec:lower}. No amount of additional precision in the one-gate certificate rules out this obstruction.

\subsection{When a local certificate controls the global loss}
Assume at all settings that $\gap_i(x)\ge\gamma>0$ and that some nonnegative constants $L_{ij}$ satisfy
\begin{equation}
 \begin{gathered}
 \norm{M_i(x_{-i})-M_i(y_{-i})}_\op\\
 \le\sum_{j\ne i}L_{ij}\dd(x_j,y_j),\\
 \rho=\max_i\frac{\sum_{j\ne i}L_{ij}}{\gamma}<1.
 \end{gathered}
 \label{eq:coupling}
\end{equation}
The condition is sufficient and can be restrictive. The gate matrices include their scalar offsets. When using \eqref{eq:coupling}, one may subtract a scalar function of the other gates from each matrix before checking the norm bound. All uses below involve differences of Rayleigh values within the same block, so those offsets cancel.

\begin{claim}{Theorem}{A global bound for weakly interacting gates}\label{thm:weak}
Under \eqref{eq:coupling} and the uniform gap assumption, a unique projective minimizer $x^*$ exists and
\begin{align}
 \max_i\dd(x_i,x_i^*)&\le\frac{\sqrt{\max_i G_i(x)/\gamma}}{1-\rho},\nonumber\\
 F(x)-F(x^*)&\le K_\rho\max_i G_i(x),\nonumber\\
 K_\rho&=d\left(1+\frac{2\rho}{(1-\rho)^2}\right).
 \label{eq:global}
\end{align}
\end{claim}
\begin{proof}
Let $T_i(x)$ be the projective bottom eigenvector in gate $i$. If two matrices $A,B$ have gaps at least $\gamma$ and respective bottom eigenvectors $u,v$, the two spectral gap inequalities imply
\[
 \begin{aligned}
 &2\gamma\,\dd(u,v)^2\\
 &\quad\le v\T Av-u\T Au+u\T Bu-v\T Bv\\
 &\quad\le 2\norm{A-B}_\op\,\dd(u,v).
 \end{aligned}
\]
The last inequality uses the projector calculation from Proposition~\ref{prop:ball}. Thus $T=(T_i)_i$ contracts the maximum projective distance by a factor at most $\rho$. The product of the finite-dimensional projective spheres is compact in this metric. The continuous loss attains its minimum, and every global minimizer is fixed by $T$. Contraction implies uniqueness. Also $G_i(x)\ge\gamma\,\dd(x_i,T_i(x))^2$. Applying the triangle inequality to $x,T(x),T(x^*)$ proves the first bound.

Replace $x_i$ successively by $x_i^*$, and let $y$ be the point just before replacement $i$. Put $D_*=\max_j\dd(x_j,x_j^*)$. Let $A_i=M_i(y_{-i})$ and $B_i=M_i(x_{-i})$. The decrease at this step satisfies
\begin{align*}
 &x_i\T A_ix_i-(x_i^*)\T A_ix_i^*\\
 &\quad\le G_i(x)+2\dd(x_i,x_i^*)\norm{A_i-B_i}_\op\\
 &\quad\le G_i(x)+2\rho\gamma D_*^2 .
\end{align*}

Scalar shifts of the matrices cancel in this calculation and the preceding one. Sum over $i$ and insert the first bound in \eqref{eq:global}.
\end{proof}

\head{A nonseparable family}
Let $v_i$ be unit vectors and $C_{ij}$ symmetric contractions in block $i$. Put
\begin{equation}
 \begin{aligned}
 F(x)={}&-\sum_i b_i(v_i\T x_i)^2\\
 &+\sum_{i<j}\mu_{ij}(x_i\T C_{ij}x_i)(x_j\T C_{ji}x_j).
 \end{aligned}
 \label{eq:example}
\end{equation}
Assume $b_i>0$, $\mu_{ij}=\mu_{ji}$ and $\sum_i b_i+\sum_{i<j}|\mu_{ij}|\le1$. A mixture of local and pairwise measurements on the product states of Section~\ref{sec:lower} realizes this loss. With $r_i=\sum_{j\ne i}|\mu_{ij}|$, the interaction part of the local matrix after removing the offset has norm at most $r_i$. Hence $\gap_i\ge b_i-2r_i$. The difference of two quadratic readouts of a contraction is at most twice the projective distance, giving $L_{ij}=2|\mu_{ij}|$. For example, $b_i=1/(2d)$ and $r_i\le1/(16d)$ allow $\gamma=3/(8d)$ and $\rho\le1/3$. The factor $1/d$ in the gap matters when comparing systems of different sizes.

\subsection{Refining the tolerance}
For a target $\tau\le1/64$, set $\tau_k=2^{-k}/64$ and let $J$ be the first index with $\tau_J\le\tau$. Run the training procedure at each tolerance, passing its terminal circuit to the next stage. Suppose an upper bound on $K_\rho$ is available, and use it in place of $K_\rho$ below if necessary. Set
\[
 B=1+\max\{512,\lceil8K_\rho\rceil\},\qquad
 \delta_k=\delta\,2^{k-J-1}/B
\]
as the cap per stage and the failure probability per call within that stage. If a stage exhausts its cap without a stop, end without a certificate.

\begin{claim}{Corollary}{Geometric refinement}\label{cor:fast}
Under the assumptions of Theorem~\ref{thm:weak}, with probability at least $1-\delta$ the procedure returns $x$ satisfying $\max_jG_j(x)\le\tau$ and $F(x)-F(x^*)\le K_\rho\tau$ using at most
\begin{equation}
  C\,\frac{dB}{\gamma\tau}\log(B/\delta)
  \label{eq:fast}
\end{equation}
shots. For absolute loss error $\epsilon$ one can take $\tau=\min\{1/64,\epsilon/K_\rho\}$.
\end{claim}
\begin{proof}
The failure allocations sum to at most $\delta$ over all permitted calls. On joint success the first stage makes at most $512$ moves. Each later stage starts with excess loss at most $K_\rho\tau_{k-1}=2K_\rho\tau_k$, hence makes at most $8K_\rho$ moves. The stop at stage $J$ gives the stated guarantees. The shot count is bounded by
\[
 \frac{CdB}{\gamma}\sum_{k=0}^J
 \frac{\log(B/\delta)+(J+1-k)\log 2}{\tau_k}.
\]
Using $\tau_J>\tau/2$ and summing the two geometric series proves \eqref{eq:fast}.
\end{proof}

At fixed $d,\gamma,\rho,\delta$, this bound scales as $1/\epsilon$ for the objective error. It is a sufficient training bound. Neither the dimension dependence in \eqref{eq:fast} nor the cost of an entire trajectory follows as a lower bound from a single decision.

\section{Certificates at finite budgets}
\label{sec:budget}
The constants in Algorithm~1 make the distinction between a rate and a device budget important. For example, at $\tau=1/64$, $\delta=1/16$, $d=1$ and $s_1=2$, even the final fit alone for an angle uses
\[
 3\left\lceil 32\cdot128^2\cdot32\log(768)\right\rceil
 =334{,}392{,}888
\]
shots under \eqref{eq:fit}. This is the literal sufficient count for that fit, not a lower bound. A less conservative option is to try the direct test before using the full decision procedure.

\head{Four-setting test for an angle}
For \eqref{eq:angle}, estimate $a,b$ by half-differences of the sample means at $0,\pi$ and $\pi/2,3\pi/2$, respectively. Using $n$ shots per setting, the probability that either estimate has error larger than $r/\sqrt2$ is at most $4\exp(-nr^2/2)$ by Hoeffding's inequality for the two weighted sums. After subtracting the constant $cI$, the matrix error is exactly the Euclidean norm of the coefficient error. Thus
\begin{equation}
 n=\left\lceil 2r^{-2}\log(4/\beta)\right\rceil
 \label{eq:four}
\end{equation}
suffices for \eqref{eq:directstop} and \eqref{eq:directmove} at failure probability $\beta$. The offset need never be estimated.

For a fixed decision, a preliminary test may spend $\delta/2$ on a preassigned gate, or split it across gates if it is to certify a stop. On an inconclusive result use independent shots for Algorithm~1 at failure probability $\delta/2$. A union bound preserves correctness. Capping the preliminary cost by $C_0d\log(1/\delta)/\tau$ for a fixed constant $C_0$ preserves the order of \eqref{eq:main}, since $\gap_j\le2$. This cap is optional for validity.

For the same one-angle tolerance and confidence as above, take $\beta=\delta/2$, $r=1/16$. Equation~\eqref{eq:four} costs $4\lceil512\log128\rceil=9{,}940$ shots. If $H=0$ and $h\ge1/4$, then $\dd(e,p)=0$ and $R(h,r)\le1/64$. More generally, for $h\ge r$ the stop test in this two-dimensional setting is
\[
  \left(\sqrt H+\frac{r}{\sqrt h}\right)^2\le\tau
\]
because $H=h\,\dd(e,p)^2$. For instance $h=1$ permits every $H\le1/256$. These are conditional statements about which fitted matrices lead to a certificate. Section~\ref{sec:ring} tests this rule with successive batches of measurements.

\head{Model error}
Suppose the target mean differs uniformly by at most $\xi$ from a separately quadratic surrogate to which the measurement model applies. A certified decrease $b$ for the surrogate implies a decrease at least $b-2\xi$ for the target. The true maximum one-gate improvement at a surrogate stop is at most $\tau+2\xi$. These inequalities follow by comparing the two endpoint values. In particular, an unknown systematic bias can invalidate monotonicity. No failure probability assigned to sampling error bounds that bias.

\section{Numerical results}
\label{sec:numerics}

\subsection{Resolving a spectral gap}
\label{sec:sim}
We first vary the gap while holding the decision fixed. For the base observable \eqref{eq:base}, every gate is already optimal. A second experiment adds the coupling in \eqref{eq:alts} to the last gate. This changes its gain to $2\tau$, making it the only valid choice for a move. The other gates retain their original local matrices.

\begin{figure*}[t]
\centering
\includegraphics[width=\textwidth]{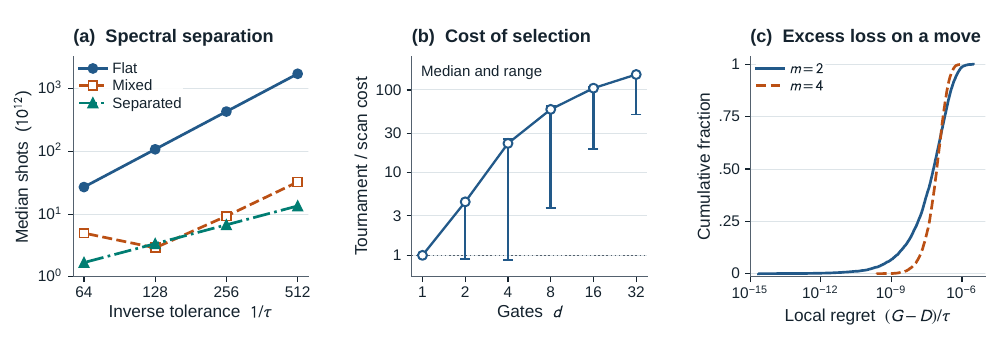}
\caption{\textbf{Binary measurements of quadratic gate losses.}
(a) Full cost of Algorithm~1 at eight fixed-axis rotations with zero gains. Flat and separated spectra have gaps $0$ and $3/8$, respectively. All 128 trials at each point cost the same. (b) Total cost divided by the cost of a simultaneous scan with the same pilot. Each point is the median of cell medians across dimensions, tolerances, profiles and both decision types. Bars span the smallest to largest cell median. The dotted line denotes equal cost. (c) Empirical distributions of the returned gate's excess loss divided by $\tau$ on all alternatives, with 8,704 moves per dimension. The allowed excess is $1/8$ in these units.}
\label{fig:spectra}
\end{figure*}

We use $m=2,4$, $d=1,2,4,8,16,32$, $\tau\in\{2^{-6},2^{-7},2^{-8},2^{-9}\}$ and $\delta=0.05$. The base gaps are either all zero, all $3/8$, or repetitions of $(0,3/128,3/32,3/8)$. For $d=2$ the mixed profile is $(0,3/8)$, and for $d=1$ we omit it. On the alternative the perturbed two-dimensional block has eigenvalues $-2\tau$ and $\gap_d+2\tau$, where $\gap_d$ is the base gap. The actual gap is $\gap_d+4\tau$ for an angle and $\gap_d+2\tau$ for a free gate because two eigenvalues remain at $\gap_d$ in the latter case.

At each setting with mean $f$, we draw an independent binomial count with parameters $n_m$ and $(1+f)/2$. This samples the sufficient statistic of $n_m$ binary outcomes. We charge every shot in the pilot, matches and final fits. Each of the 272 configurations has 128 trials, using PCG64 with seed 20261225 and a separate stream per configuration. The comparison in Fig.~\ref{fig:spectra}(b) uses the exact cost of the simultaneous scan conditional on the realized pilot. Only Algorithm~1 determines the simulated decisions.

\head{Two regimes}
With eight angles, tightening $\tau$ from $1/64$ to $1/512$ raises the median base cost from $2.699\times10^{13}$ to $1.727\times10^{15}$ shots for flat spectra. At gap $3/8$ it rises from $1.687\times10^{12}$ to $1.349\times10^{13}$. The respective factors of 64 and 8, to the precision shown, have a simple origin. A flat gate reaches the floor $s=\tau$, so that its score fit costs order $\tau^{-2}$. A gate with gap $3/8$ consistently selects $s=1/4$, giving order $\tau^{-1}$. For the mixed profile, halving $\tau$ from $1/64$ to $1/128$ actually lowers the cost from $4.98\times10^{12}$ to $2.90\times10^{12}$. The two smallest gaps now occupy different groups. Each of the four groups contains only two gates, so no second round is needed.

\head{Selection cost}
At $d=32$ with flat angle gates and $\tau=1/64$, the tournament accounts for $99.98\%$ of the $3.286\times10^{14}$ shots on the base instance. A simultaneous scan including the pilot costs $2.141\times10^{12}$ shots. The factor of $153.4$ comes from the shrinking accuracy allowances in the last few rounds. Across the grid the scan costs less in every trial with $d\ge8$. Thus the absence of a multiplicative $\log d$ in the bound coexists with a substantial finite-size cost for this choice of tournament schedule.

\head{Decisions}
All 17,408 base trials stopped. All 17,408 alternatives selected the perturbed gate, with maximum $(G-D)/\tau$ below $3.061\times10^{-6}$. The preliminary scales did fluctuate. For one angle with zero base gap and $\tau=1/64$, the alternative has gap exactly $4\tau$. Of the 128 pilot runs, 69 stopped at $4\tau$ and 59 at $2\tau$. Both choices led to valid replacements. Across all configurations $\sum_j u_j/\cost_\tau$ lay between 1 and 3.

\subsection{Training on a four-spin ring}
\label{sec:ring}
How often can a direct certificate resolve the gate decision during training? We simulate a periodic four-site transverse-field Ising model with normalized Hamiltonian
\[
 \mathcal H=-\frac18\sum_{i=1}^4 (Z_iZ_{i+1}+X_i),
 \qquad Z_5=Z_1 .
\]
The circuit starts in $\ket{0000}$, applies one independent $R_y$ rotation per qubit, a ring of nearest-neighbor controlled-$Z$ gates, then a second layer of independent $R_y$ rotations. A shot measures one of the eight signed terms, chosen uniformly. The simulation computes the corresponding binary probabilities from a state vector. The training rule sees only the sampled counts.

\begin{figure*}[t]
\centering
\includegraphics[width=\textwidth]{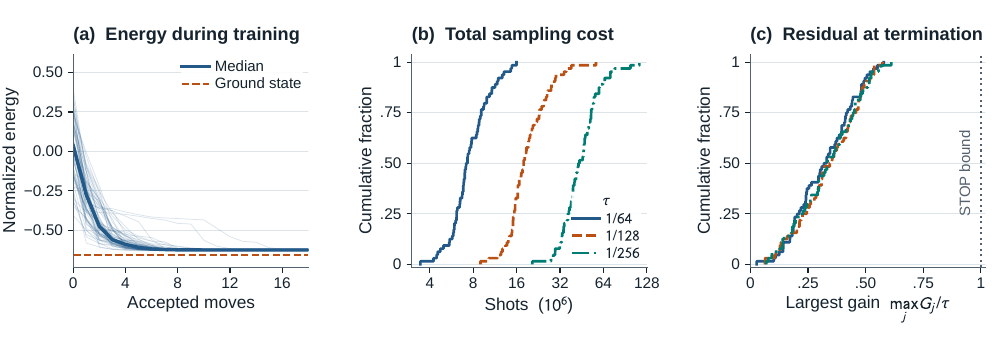}
\caption{\textbf{Training with direct four-setting certificates.}
(a) Exact energy along each of 64 sampled trajectories at $\tau=1/256$. The median includes the last value of each completed run at all subsequent steps. The dashed line marks the lowest eigenvalue of $\mathcal H$.
(b) Empirical distribution of the total shots through the final stop, including shots spent on gates subsequently set aside.
(c) Largest attainable one-gate decrease at the terminal circuit, in units of $\tau$. Each tolerance uses the same 64 starting circuits and independent shot streams.}
\label{fig:ising}
\end{figure*}

We use the direct tests in Fig.~\ref{fig:certificate} with a sequence of radii. At the start of each decision all eight gates are active. At look $k\ge1$ each active gate has accumulated $n_k=128\cdot2^{k-1}$ shots per setting. With $B_\tau$ from Corollary~\ref{cor:training}, take
\[
 \beta_k=\frac{\delta}{B_\tau d\,k(k+1)},\quad
 r_k=\sqrt{\frac{2\log(4/\beta_k)}{n_k}} .
\]
We first test every active gate for a move. Among those passing \eqref{eq:directmove} we select the largest lower bound $H-2r_k\dd(e,p)$, breaking ties by gate index. If none qualifies, we set aside gates passing \eqref{eq:directstop} until the next circuit change. We stop when all gates have passed that test.

The sum of the failure allocations over calls, gates and looks is at most $\delta$. Each decision terminates because $R(h,r)\le2r$. Once $r\le\tau/16$, failure of the move test implies $H<\tau/4+2r$. The stop bound is then less than $\tau/4+6r\le5\tau/8$. This procedure uses the overlap in \eqref{eq:contract} and a separate error allocation for every gate.

For each of 64 initial angle vectors sampled uniformly on $[-\pi,\pi)^8$, we run the three tolerances in Table~\ref{tab:ising} at $\delta=0.05$ (PCG64 seed 410293). We evaluate each accepted update and each stop against the exact local sinusoid. All 1,284 moves reduced the loss by at least $0.508\tau$ and had local regret below $0.012\tau$. Across the 192 stops the largest residual was $0.612\tau$ to three decimals.

\begin{table}[tb]
\centering
\caption{Medians over 64 initial circuits per tolerance. Total shots include the last decision. The exact ground energy is $-0.65328148$.}
\label{tab:ising}
\small
\begin{tabular*}{\columnwidth}{@{\extracolsep{\fill}}lrrr@{}}
\toprule
$\tau$ & Moves & Total shots & Final energy\\
\midrule
$1/64$  & 5 & 7,217,152 & $-0.61551$\\
$1/128$ & 6 & 17,891,328 & $-0.62146$\\
$1/256$ & 8 & 43,286,528 & $-0.62448$\\
\bottomrule
\end{tabular*}
\end{table}

The median final energy decreases as the certificate tightens (Fig.~\ref{fig:ising}). At the finest tolerance it remains about $0.0288$ above the ground energy, over seven times $\tau$. The certificate bounds the gain from one rotation. Circuit expressivity and joint changes of several gates can both affect this energy difference.

\subsection{A single threshold for noisy gains}
\label{sec:benchmark}
A separate benchmark isolates the statistical cost of resolving a strict threshold. Here a sample provides direct information about a gate's gain. For $R_0=1/2$ the observation $X\in\{-1,1\}$ has
\begin{equation}
 \Pr(X=1)=\frac12+\frac{G-\tau/4}{2R_0}.
 \label{eq:scalar}
\end{equation}
The estimate is $\widehat G=\tau/4+R_0\bar X$. At look $k$, the two-sided Hoeffding radius is
\[
 R_0\sqrt{\frac{2}{n_k}\log\frac{2d\,k(k+1)}{\delta}} .
\]
The protocol starts at 128 shots per gate and increases cumulative counts geometrically by a factor of approximately 1.25. A lower endpoint above $\tau/4$ triggers a move. A gate whose upper endpoint lies below $\tau/4$ can be retired. A stop requires retirement of every gate. Unresolved runs at the cap of two million shots per gate count as abstentions. The telescoping allocation controls all scheduled looks jointly \cite{hoeffding,howard}.

\begin{figure*}[t]
\centering
\includegraphics[width=\textwidth]{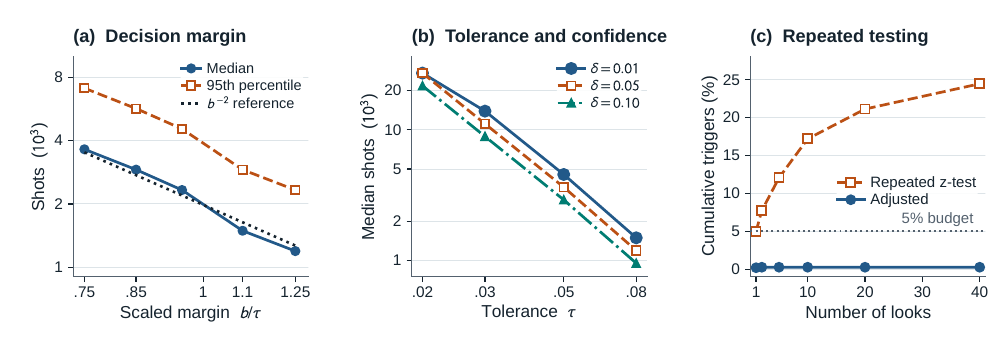}
\caption{\textbf{Sampling a gain directly.}
(a) Median and 95th percentile of the shot count at five positive margins $b=G-\tau/4$ (E2). The dotted line has fixed slope $-2$ with a fitted intercept on logarithmic axes.
(b) Median count on the tolerance and confidence grid (E5). The two upper series coincide at $\tau=0.02$.
(c) Cumulative trigger fractions on the same null paths under repeated nominal $5\%$ tests and a time-adjusted rule. Each look adds 200 observations. The horizontal line marks the total error budget.}
\label{fig:calibration}
\end{figure*}

This experiment (seed 20261224) uses a default $\tau=0.05$ and resolves a stricter stop condition than \eqref{eq:contract}. It observes neither a matrix nor a candidate eigenvector. Its margin $b=|G-\tau/4|$ can vanish at a positive spectral gap. The tolerance and confidence sweeps extend beyond the parameters of Theorem~\ref{thm:main}.

\head{Error frequencies and resolution}
The 24 configurations of E1 combine $d\in\{1,8\}$, $\delta\in\{0.01,0.05,0.10\}$ and gain profiles indexed by $G/\tau\in\{0,1/8,1,2\}$, with 700 repetitions each. There were eight moves in 8,400 low-gain trials and no stops in 8,400 high-gain trials, with no abstentions. The largest low-gain move frequency in any cell was $2/700$. At $G=\tau$ a stop would be allowed by \eqref{eq:contract}.

For E2, least squares on the logarithms of the five medians and margins gives a slope of $-2.27$ ($R^2=0.990$). The coefficient of variation of $b^2$ times the median count is $6.3\%$. At $\delta=0.05$, the four E5 medians give a slope of $-2.25$ against $\tau$ on logarithmic axes. These finite-grid slopes describe the resolution of a noisy scalar mean. Figure~\ref{fig:calibration}(c) shows the cost of ignoring repeated looks. After 40 looks the cumulative trigger fraction reached $24.47\%$ for the repeated $z$-test and $0.27\%$ for the adjusted rule.

\begin{figure*}[t]
\centering
\includegraphics[width=\textwidth]{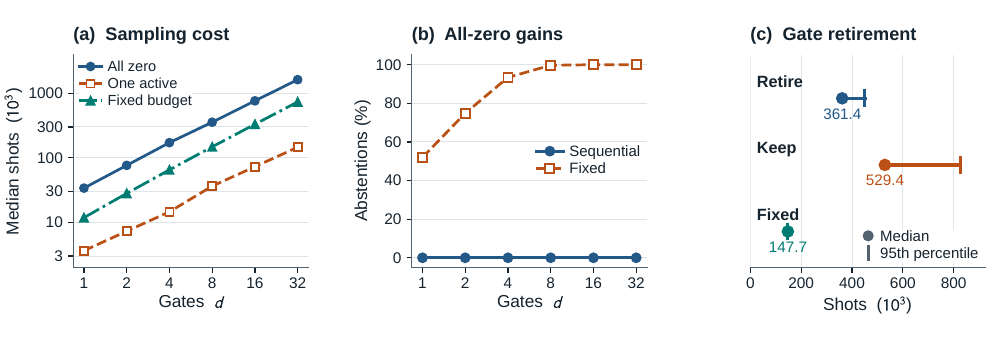}
\caption{\textbf{Sampling cost and abstention.}
(a) Median total count for the sequential rule with all gains zero or a single active gate, and the common fixed budget (E3).
(b) Fraction of all-zero trials ending without a decision. Both procedures resolve all recorded single-active trials.
(c) Separate eight-gate comparison (E6). Dots and labels show medians in thousands of shots. Segments extend to the 95th percentile. The fixed design spends its entire budget on every run.}
\label{fig:retirement}
\end{figure*}

\head{Cost and completion}
In E3, with all gains zero, the median sequential count grows from 33,882 at $d=1$ to about $1.62\times10^6$ at $d=32$. The descriptive log--log slope is $1.11$. This rule splits its budget across gates, so its radius contains $\log d$. The fixed totals coincide with
\[
 d\left\lceil\frac{2R_0^2}{(\tau/4)^2}
 \log\frac{2d}{0.05}\right\rceil .
\]
For a zero gain this sets the fixed radius almost exactly at the distance to the threshold. A single gate then has roughly even odds of clearing the upper-endpoint test, so the chance of resolving all gates falls rapidly with $d$.

At $d=8$, the sequential rule spends a median of 355,543 shots against 147,672 for the fixed design. The latter abstains in $99.71\%$ of trials, compared with zero observed abstentions under sequential sampling. With a single active gate, both rules reach decisions and the sequential median falls to 36,384 (Fig.~\ref{fig:retirement}). In the separate E6 ablation, retiring resolved gates reduces the median from 529,400 to 361,403 shots, a $31.7\%$ reduction. The mean falls by $38.8\%$. These comparisons concern different stopping policies and different instance profiles.

\begin{figure*}[t]
\centering
\includegraphics[width=\textwidth]{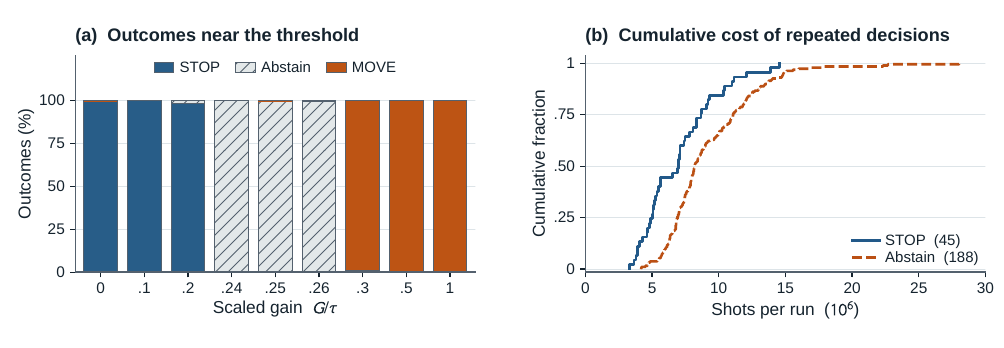}
\caption{\textbf{Abstention at a strict decision boundary.}
(a) Outcomes at nine distinct gains (E4, 700 repetitions per gain). The horizontal positions are categorical. (b) Empirical distributions of total cost conditional on the terminal outcome in the repeated-gain benchmark (E7). All 233 runs enter the plot.}
\label{fig:threshold}
\end{figure*}

\head{Abstention near the threshold}
At $G/\tau=0.24,0.25,0.26$, respectively, 698, 698 and 691 of 700 trials abstained (E4). At $G/\tau=0.20$ and $0.30$ the corresponding counts were 12 and 6. The narrow band of unresolved decisions in Fig.~\ref{fig:threshold}(a) occurs where the direct certificate of Fig.~\ref{fig:certificate} can already permit a stop. In a separate set of 233 repeated-gain trajectories (E7), 45 ended with a stop and 188 with an abstention. Their respective median costs were 6.98 and 8.19 million shots. These trajectories follow an abstract gain process. The contrast with the ring experiment illustrates the different questions posed by the two stop rules. Their shot counts depend on different observation laws.

\head{Integer cost of the pilot}
Table~\ref{tab:pilot} charges all pilot scales through $s_{\min}$ (E8). We use $r=s/8$ exactly and round up at each setting as in \eqref{eq:fit}.

\begin{table}[tb]
\centering
\caption{Full pilot cost per gate, in shots. The parameter grid here is for accounting only. Comparison rounds are excluded.}
\label{tab:pilot}
\small
\begin{tabular*}{\columnwidth}{@{\extracolsep{\fill}}llrr@{}}
\toprule
$\tau$ & $\delta$ & $m=2$ & $m=4$\\
\midrule
0.02 & 0.01 & 158,948,883 & 2,253,972,150\\
0.02 & 0.05 & 127,553,256 & 1,835,363,780\\
0.05 & 0.01 & 32,313,924 & 464,509,520\\
0.05 & 0.05 & 26,084,235 & 381,447,070\\
\bottomrule
\end{tabular*}
\end{table}

\section{Conclusion}
We have established the shot cost of certifying single-gate updates
in variational quantum circuits. For a linear readout with bounded
per-shot outcomes and a local quadratic gate model with spectral gap
$\Delta_j$, an adaptive multi-scale procedure chooses, with
probability at least $1-\delta$, between stopping when every gate
gain is below the target resolution $\tau$ and moving to a
replacement that recovers at least $\tau/4$ of the available loss
decrease. Its expected and high-probability cost is logarithmic in
$1/\delta$ and proportional to
$\sum_j[\tau(\Delta_j+\tau)]^{-1}$, without requiring prior
knowledge of the gaps. A matching converse holds when all gates vary
simultaneously, for adaptive joint queries and arbitrary single-copy
quantum probes, so the dependence on $\tau$ and $\Delta_j$ is
intrinsic rather than an artifact of the elimination strategy. The
matrix accuracy needed for certification interpolates from order
$\tau$ near a nearly degenerate minimum to order
$\sqrt{\tau\Delta_j}$ at a well-separated one.

The certificate composes directly with a variational training loop.
At fixed tolerance, accepted moves decrease the loss monotonically,
and the total shot count is controlled by the accumulated
gap-dependent weights. Under a weak-interaction condition between
gates, the same local certificates yield a global suboptimality
bound, and geometric refinement extends the guarantee to a target
error $\epsilon$. When a measurement scale is already known, a
fixed four-setting angle test provides a smaller-constant
alternative to the full multi-scale scan, and gates whose gains lie
in the overlap region need not have the sign of an arbitrarily small
margin resolved.

Numerically, flat spectra exhibit the predicted $\tau^{-2}$ cost
scaling, whereas separated spectra incur the milder gap-dependent
cost: reducing $\tau$ eightfold raises the median shot count by
factors of approximately $64$ and $8$ in the two regimes. Late
tournament rounds dominate the finite-budget cost, while the pilot
allocation determines the cheaper comparison strategy for equal
block dimensions. A four-spin Ising demonstration confirms that
certified decisions drive training at budgets of order $10^7$ shots
without resolving margins below the chosen tolerance. The practical
prescription is to allocate shots according to local curvature and
decision margin, rather than uniformly across gates, spending
measurements only on comparisons that determine whether the current
gate can be improved by more than the target resolution.

\section*{Data and code availability}
The supplementary archive contains the trial records and simulation code for the quadratic gates and Ising ring, numerical tables for the direct-gain benchmark, and scripts for all figures and cost checks. The direct-gain analysis uses aggregate results for E1--E6 and individual records for E7. The simulations use classical draws from binary outcome distributions.

\section*{Author contributions}
Boxuan Ai led this work, including conceptual development, the
theoretical analysis and proofs, the numerical implementation, and
the writing of the original draft. Yueyue Shi, Pengfei Gao, and
Hongbao Liu supervised the project, provided scientific guidance and
computational resources, and reviewed and edited the manuscript.
Boxuan Ai is the corresponding author.

A large-language-model-based writing assistant was used solely for
minor grammar and wording polishing. All research ideas, derivations,
proofs, simulations, and conclusions were produced, verified, and
approved by the authors, who take full responsibility for the
manuscript.

\onecolumngrid
\end{document}